\documentclass[11pt]{article}

\usepackage[preprint]{acl}
\usepackage{times}
\usepackage{latexsym}
\usepackage[T1]{fontenc}
\usepackage[utf8]{inputenc}
\usepackage{microtype}
\usepackage{inconsolata}
\usepackage{graphicx}
\usepackage{booktabs}
\usepackage{amsmath,amssymb}

\newcommand{\sys}{SimProgrammer}

\title{SimProgrammer:\\ Simulating Human Behaviors with LLM-generated Programs}

\author{Daisuke Kikuta \\
  NTT, Inc. \\
  \texttt{daisuke.kikuta@ntt.com}}

\begin{document}
\maketitle

\begin{abstract}
This paper introduces SimProgrammer, a general-purpose framework for simulating human decision-making using programs generated by large language models (LLMs). 
Given a task description, our framework uses an LLM to generate both a simulation environment and an optimized program that models how human participants make decisions within that environment. It then runs the simulation and evaluates the program’s performance, thereby automating the entire workflow from simulation setup to evaluation.
In addition to the automation workflow, we propose a general template for behavioral programs and an iterative optimization method that guides the LLM’s search for task-specific programs that generalize to unseen participants.
We evaluate our method on seven decision-making tasks using our framework. 
The results demonstrate that it reproduces observed human behavior as accurately as or more accurately than existing methods on most tasks.
The code and docs are available at \url{https://github.com/ntt-dkiku/sim-programmer}.
\end{abstract}

\section{Introduction}

Simulating human decision-making has long required experts to manually design behavioral models and implement them as task-specific programs~\citep{bierlaire2001acceptance,collins2012how,nay2016predicting}.
Recently, large language models (LLMs) have been used to reduce this manual effort, either by prompting an LLM to act as a participant~\citep{argyle2023out,aher2023using,horton2023homo} or by having it write the behavioral model as a program
\citep{rmus2025generating,castro2025discovering}.
However, applying either approach to a new task still requires researchers to manually build the simulation environment and evaluate the simulated behavior.

Automating the entire process allows practitioners to quickly conduct simulations and use the resulting simulations to inform real-world decisions.
For researchers, the generated programs can serve as baselines for their proposed models or as starting points for developing new models of human decision-making.

To this end, this paper proposes \sys{}, a general-purpose framework that automates the entire simulation programming process. 
Given a task description, our framework uses an LLM to generate both a simulation environment and a program that models how humans make decisions within that environment. It then automatically runs the simulation and evaluates the program’s performance. It supports various interfaces such as GUI, CLI, and API, so anyone can easily use it.

In addition to the automation framework, we propose a general template for behavioral programs and an iterative optimization method that guides the LLM’s search for task-specific programs. They are used in the program generation phase in our framework.
With our framework, we evaluate our method on seven behavioral simulation benchmarks, including the repeated prisoner's dilemma, the public goods game, intercity travel mode choice, airline itinerary choice, and three learning and decision-making tasks.
The results show that our method reproduces observed human behavior as accurately as or more accurately than the existing methods on most benchmarks.

\begin{figure*}[t]
\centering
\includegraphics[width=\textwidth]{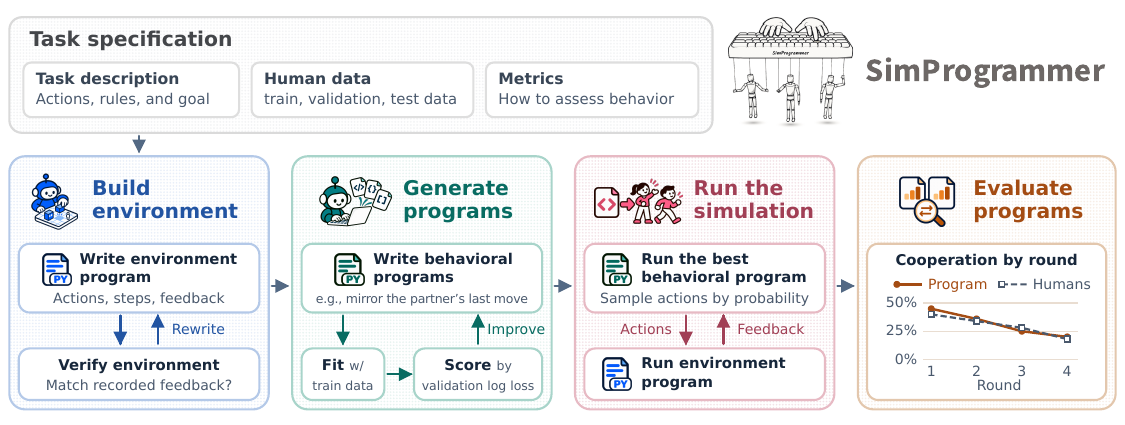}
\caption{Overview of \sys{}. Given a task specification, it automatically builds the simulation environment, generates a behavioral program, runs the simulation, and evaluates the simulated behavior.}
\label{fig:architecture}
\end{figure*}

In summary, our contributions are threefold.

\begin{itemize}\itemsep0pt
\item We propose a general-purpose framework to automate the entire process of human simulation programming (\S\ref{sec:system}).
\item We propose a general template for behavioral programs and an iterative optimization method that guides the LLM’s search for task-specific programs (\S\ref{sec:programs}).
\item We package our framework as an integrated system that provides useful features at each phase and supports a range of interfaces, including a GUI, a CLI, and an API (Figure~\ref{fig:gui}).
\end{itemize}

\section{\sys{}}
\label{sec:system}

Figure~\ref{fig:architecture} shows the overview of SimProgrammer. Given a task specification, it automates the entire process of human simulation programming from the environement construction to program generation, simulation exection, and evaluation. In the following, we describe the details of each phase.

\subsection{Input}

Our framework first takes three inputs: a task description, human data, and evaluation metrics. The task description is written in natural language and specifies who makes decisions, in what situations, which actions are available, and what rules govern the task. It also states which aspects of human behavior the simulation should reproduce. Human data is tabular records of actual participants’ behavior, split in advance into training, validation, and test sets. The framework uses the training data to estimate program parameters, the validation data to improve and select candidate programs, and the test data for final evaluation. Metrics can be specified in natural language or provided as a Python script.

\subsection{Environment Construction}

Given the inputs, an LLM generates a Python script for the simulation environment. The script defines the actions available to participants, sets the number of rounds per episode, and computes the feedback each participant receives after each round. In the repeated prisoner’s dilemma, for example, the script computes each player’s payoff based on the actions both players chose in that round. To validate the script, the framework replays the recorded actions in their original order and checks whether the feedback generated by the script matches the feedback recorded in the training data. It also checks whether an episode can run to completion when actions are selected at random.
If either check fails, the framework sends the script and details of the failure back to the LLM for revision. The framework repeats this process until the revised script passes both checks.

\subsection{Behavioral Program Generation}
\label{sec:programs}

\begin{figure*}[t]
\centering
\includegraphics[width=\textwidth]{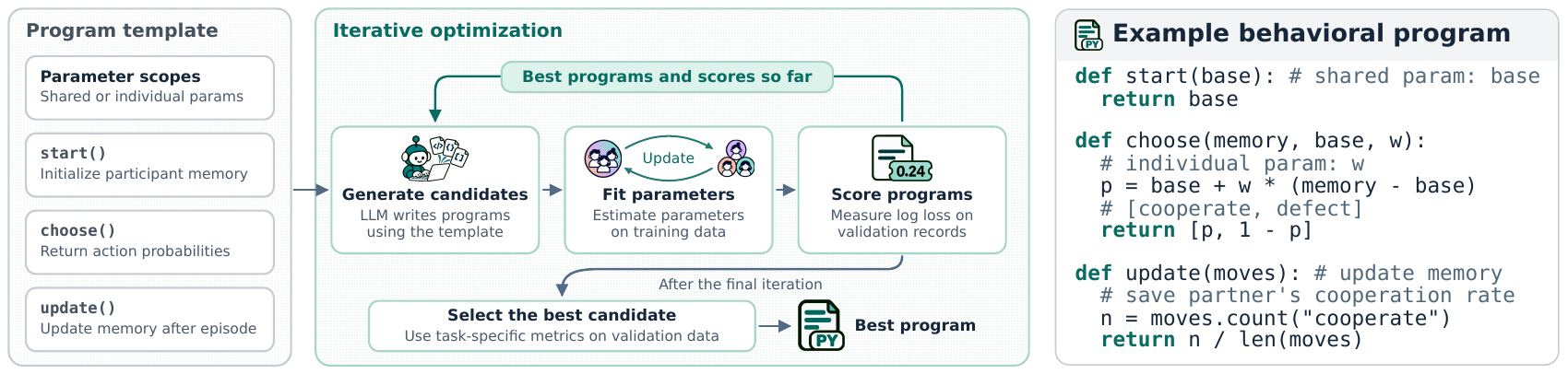}
\caption{Overview of our proposed behavioral program template and iterative optimization method. 
In the optimization loop, the LLM first generates candidate behavioral programs using the template. Our framework then fits and scores each candidate and gives the best programs so far back to the LLM along with their scores. The LLM uses this feedback to generate improved candidates in the next iteration.
}
\label{fig:program-generation}
\end{figure*}

After that, the LLM generates a Python script for simulating participants in the generated environment.
Figure~\ref{fig:program-generation} shows our proposed general template for behavioral programs and an iterative optimization method that guides the LLM’s search for task-specific programs. In the following, we describe the details of each component.

\paragraph{Notation.}
An episode $e$ is one complete run of a task and consists of $L_e$ decision steps.
Its condition $c_e$ specifies the task settings for that episode.
At step $t\in\{1,\dots,L_e\}$, participant $i$ chooses an action $a_{i,e,t}$.
The history $h_{i,e,t}$ consists of the participant's own actions,
the actions of others they have observed, and the feedback they have
received before step $t$ in the current episode. 

\paragraph{Programs.}
We propose a common template for behavioral programs. Each program
defines three functions: $f_{\mathrm{start}}$ initializes a
participant's memory, $f_{\mathrm{choose}}$ returns action probabilities
at each step, and $f_{\mathrm{update}}$ updates the participant's memory
at the end of each episode.
Participant $i$'s memory $m_{i,e}$ captures the influence of earlier
experiences on their choices in the current episode $e$.

Our template separates the parameters used by each function into
those shared by all participants ($\theta$) and those specific to
participant $i$ ($\phi_i$).
We denote the parameters shared by all participants by $\theta$ and the parameters of participant $i$ by $\phi_i$.
This allows a single program to apply the same decision rules to all participants while capturing individual differences in how they choose actions.

Before the first episode, the program initializes the participant's
memory as
\begin{equation}
m_{i,1} = f_{\mathrm{start}}(\theta, \phi_i, c_1).
\end{equation}
At step $t$ of episode $e$, the probability of choosing action $a$ is determined by
\begin{equation}
p_f(a \mid i,e,t) =
f_{\mathrm{choose}}(a; \theta, \phi_i, m_{i,e}, c_e, h_{i,e,t}).
\label{eq:choose}
\end{equation}
After the final step, the program updates the memory for the next
episode as
\begin{equation}
m_{i,e+1} =
f_{\mathrm{update}}(\theta, \phi_i, m_{i,e}, c_e, h_{i,e,L_e+1}).
\end{equation}

The LLM writes candidate programs that include these three functions and declare the shared and individual parameters in a Python script, as shown in the rightmost panel of Figure~\ref{fig:program-generation}.

\paragraph{Parameter fitting.}
\label{sec:fitting}

We then alternately fit the individual and shared parameters of each
candidate program to the training data.
For participant $i$, the log likelihood is
\begin{equation}
\ell_i(\theta, \phi_i) = \textstyle\sum_{e} \sum_{t=1}^{L_e} \log p_f(a_{i,e,t} \mid i, e, t).
\label{eq:loglik}
\end{equation}

With $\theta$ fixed, we estimate each $\phi_i$
using the participant's own records and a Gaussian prior on the
unconstrained scale of the parameters. Let $z_i$ denote $\phi_i$
on this scale, and let $\mu_{i,k}$ and $\sigma_k$ denote the prior
mean and standard deviation for parameter $k$. We estimate
\begin{equation}
\hat{\phi}_i =
\arg\max_{\phi_i}
\left[
\ell_i(\theta,\phi_i)
-\frac{1}{2}\sum_k
\left(\frac{z_{i,k}-\mu_{i,k}}{\sigma_k}\right)^2
\right].
\end{equation}

After fitting the individual parameters, we update their Gaussian
prior. By default, its mean is the average of the fitted values on the
unconstrained scale.
When participant attributes are available, we also evaluate a variant
that predicts the prior mean from those attributes using ridge
regression. We update the prior variance using a Laplace-approximated
EM update, adding the mean posterior variance to the variance of the
individual estimates around their prior means.

With the individual estimates fixed, we update $\theta$ by maximizing
the total log likelihood across the set of training participants $\mathcal{T}$:
\begin{equation}
\hat{\theta} = \arg\max_{\theta}
\sum_{i \in \mathcal{T}} \ell_i(\theta, \hat{\phi}_i).
\end{equation}

We repeat these steps until the absolute change in training log
likelihood per observed action is less than $10^{-4}$.

\paragraph{Feedback and program selection.}
\label{sec:feedback}

After fitting the parameters, we score each candidate by its log loss
on the validation data. For unseen participants, we compute the
likelihood of the observed actions using each training participant's
fitted individual parameters and average the resulting likelihoods.
In tasks with one step per episode, we do this separately for each
observed action. In tasks with multiple steps per episode, we compute
the joint likelihood of each participant's observed actions using the
same individual parameters throughout. Let $u \in \mathcal{U}$ index
an action in the first case and a participant in the second, and let
$\ell_u$ denote the corresponding log likelihood. Let $N$ be the total
number of observed actions in the validation data. The validation log
loss is then given by
\begin{equation}
s(f) = -\frac{1}{N} \sum_{u \in \mathcal{U}}
\log\left[\frac{1}{|\mathcal{T}|} \sum_{i \in \mathcal{T}}
\exp\!\bigl(\ell_u(\hat{\theta}, \tilde{\phi}_{u,i})\bigr)\right].
\label{eq:score-new}
\end{equation}
We use $\tilde{\phi}_{u,i}=\hat{\phi}_i$ when fitting
without participant attributes. 
When we use participant attributes, 
the unconstrained value of \(\tilde{\phi}_{u,i}\) is \(\hat z_i+\mu_u-\mu_i\), where \(\mu_u\) and \(\mu_i\) are the prior means of the validation and training participants, respectively.

For the same participants, we score their later actions using
their own fitted parameters and carry forward their memory from
the training episodes:
\begin{equation}
s(f) = -\frac{1}{N} \sum_{j \in \mathcal{V}}
\ell_j(\hat{\theta}, \hat{\phi}_j),
\label{eq:score-seen}
\end{equation}
where $\mathcal{V}$ is the set of validation participants and
$\ell_j$ is computed on their observed actions in the validation data.

For the next iteration, we give the LLM the programs with the lowest validation log loss so far, along with their scores.
We then ask the LLM to write new programs that capture behavior the earlier candidates miss. We repeat the cycle of generating, fitting, and scoring candidates until we reach the predefined limit on the total number of candidates.

After the final iteration, we select one fitted program using the
task-specific metrics on the validation data. Let $\mathcal{F}$ be
the set of fitted candidates and $M_k(f)$ be the value of metric $k$,
with lower values indicating better performance. We divide each metric
by its best value across candidates and minimize the geometric mean
of the ratios:
\begin{equation}
f^* = \arg\min_{f \in \mathcal{F}}
\Biggl[\prod_{k=1}^K
\frac{M_k(f)+\varepsilon}
{\min_{f' \in \mathcal{F}} M_k(f')+\varepsilon}\Biggr]^{1/K},
\label{eq:select}
\end{equation}
where $\varepsilon=10^{-12}$ keeps the ratios defined when a metric
is zero.

\subsection{Simulation Execution} 
Our framework runs the simulation by having the selected behavioral program and the environment program interact with each other. At each step, it samples an action for each participant from the distribution returned by the behavioral program (Eq.~\ref{eq:choose}):
\begin{equation}
a_{i,e,t} \sim p_{f^{*}}(\cdot \mid i, e, t).
\end{equation}
The framework passes the sampled actions to the environment program, which returns feedback for that step. It then adds the observed actions and the feedback to each participant’s history and uses the updated histories to sample the next actions. The framework repeats this interaction throughout the episode. 
At the end of each episode, the framework updates each participant’s memory for the next episode.

To simulate an unseen participant, the framework samples one training participant uniformly at random and uses their fitted individual parameters, with the same adjustment as in validation when participant attributes are used.

\subsection{Program Evaluation}
Finally, our framework evaluates the selected behavioral program on the test data. It runs a generated or user-provided evaluation script to compare the simulated behavior with the observed human behavior and reports the specified metrics. Even without test data, users can specify new conditions and analyze the predicted behavior in the GUI. See \S\ref{sec:user_interface} for an example.

\providecommand{\pms}[2]{#1{\scriptsize$\pm$#2}}
\providecommand{\pend}{{\scriptsize\textcolor{gray}{pending}}}
\providecommand{\two}{$^{\dagger}$}
\providecommand{\onerun}{$^{\ddagger}$}
\providecolor{rankfirst}{RGB}{200,30,30}
\providecolor{ranksecond}{RGB}{30,80,200}
\begin{table*}[t]
\centering\footnotesize
\setlength{\tabcolsep}{3pt}
\resizebox{\textwidth}{!}{%
\begin{tabular}{@{}lccccccccc@{}}
\toprule
 & \multicolumn{3}{c}{Prisoner's dilemma} & \multicolumn{2}{c}{Public goods game} & \multicolumn{2}{c}{Swissmetro} & \multicolumn{2}{c}{Airline} \\
\cmidrule(lr){2-4}\cmidrule(lr){5-6}\cmidrule(lr){7-8}\cmidrule(l){9-10}
Method & Log loss~$\downarrow$ & Coop.~$\downarrow$ & Round 1~$\downarrow$ & Log loss~$\downarrow$ & Contrib.~$\downarrow$ & Log loss~$\downarrow$ & Acc.~$\uparrow$ & Log loss~$\downarrow$ & Acc.~$\uparrow$ \\
\midrule
Multinomial logit & 0.329 & \textcolor{rankfirst}{\textbf{0.0193}} & \textcolor{rankfirst}{\textbf{0.0152}} & 2.185 & 5.68 & 0.792 & 0.641 & 0.647 & 0.718 \\
XGBoost & \pms{0.296}{0.002} & \pms{0.0527}{0.0071} & \pms{0.0564}{0.0061} & \pms{\textcolor{rankfirst}{\textbf{2.019}}}{0.007} & \pms{5.69}{0.16} & \pms{\textcolor{rankfirst}{\textbf{0.659}}}{0.005} & \pms{\textcolor{rankfirst}{\textbf{0.717}}}{0.003} & \pms{0.724}{0.024} & \pms{0.697}{0.007} \\
LLM agents & -- & \pms{0.0339}{0.0014} & \pms{0.0615}{0.0023} & -- & \pms{64.38}{0.82} & -- & \pms{0.651}{0.004} & -- & \pms{0.701}{0.003} \\
GeCCo & \pms{0.342}{0.013} & \pms{0.0496}{0.0025} & \pms{0.0427}{0.0112} & \pms{2.611}{0.045} & \pms{6.19}{0.21} & \pms{0.729}{0.011} & \pms{0.639}{0.010} & \pms{\textcolor{ranksecond}{\underline{0.643}}}{0.008} & \pms{\textcolor{ranksecond}{\underline{0.721}}}{0.002} \\
CogFunSearch & \pms{\textcolor{ranksecond}{\underline{0.291}}}{0.004} & \pms{\textcolor{ranksecond}{\underline{0.0279}}}{0.0166} & \pms{0.0349}{0.0107} & \pms{\textcolor{ranksecond}{\underline{2.082}}}{0.034} & \pms{\textcolor{rankfirst}{\textbf{5.44}}}{0.11} & \pms{0.699}{0.008} & \pms{0.681}{0.011} & \pms{0.660}{0.012} & \pms{0.715}{0.003} \\
\midrule
\sys{} & \pms{\textcolor{rankfirst}{\textbf{0.247}}}{0.003} & \pms{0.0321}{0.0152} & \pms{\textcolor{ranksecond}{\underline{0.0239}}}{0.0097} & \pms{2.097}{0.013} & \pms{\textcolor{ranksecond}{\underline{5.65}}}{0.33} & \pms{\textcolor{ranksecond}{\underline{0.663}}}{0.002} & \pms{\textcolor{ranksecond}{\underline{0.698}}}{0.005} & \pms{\textcolor{rankfirst}{\textbf{0.632}}}{0.007} & \pms{\textcolor{rankfirst}{\textbf{0.725}}}{0.002} \\
\bottomrule
\end{tabular}}
\caption{Results on benchmarks that predicts the behaviors of unseen participants.
The best and second-best results are shown in
\textcolor{rankfirst}{\textbf{bold red}} and
\textcolor{ranksecond}{\underline{underlined blue}}, respectively. Subscripted $\pm$  values indicate std over three runs.
}
\label{tab:main-new}
\end{table*}

\begin{table*}[t]
\centering\footnotesize
\setlength{\tabcolsep}{5pt}
\begin{tabular}{@{}lcccccc@{}}
\toprule
 & \multicolumn{2}{c}{MADM} & \multicolumn{2}{c}{RLWM} & \multicolumn{2}{c}{Two-step} \\
\cmidrule(lr){2-3}\cmidrule(lr){4-5}\cmidrule(l){6-7}
Method & Log loss~$\downarrow$ & Acc.~$\uparrow$ & Log loss~$\downarrow$ & Learning curve~$\downarrow$ & Log loss~$\downarrow$ & Stay prob.~$\downarrow$ \\
\midrule
Multinomial logit & 0.162 & 0.923 & 1.107 & 0.1911 & 1.330 & 0.0412 \\
XGBoost & \pms{0.272}{0.003} & \pms{0.901}{0.000} & \pms{1.416}{0.038} & \pms{0.2604}{0.0065} & \pms{1.198}{0.038} & \pms{0.0159}{0.0110} \\
LLM agents & -- & \pms{0.855}{0.011} & -- & \pms{0.0418}{0.0002} & -- & \pms{0.0284}{0.0023} \\
GeCCo & \pms{\textcolor{ranksecond}{\underline{0.162}}}{0.008} & \pms{0.928}{0.010} & \pms{\textcolor{ranksecond}{\underline{0.681}}}{0.007} & \pms{\textcolor{ranksecond}{\underline{0.0072}}}{0.0013} & \pms{\textcolor{ranksecond}{\underline{1.164}}}{0.025} & \pms{0.0127}{0.0068} \\
CogFunSearch & \pms{0.171}{0.009} & \pms{\textcolor{ranksecond}{\underline{0.928}}}{0.004} & \pms{0.683}{0.003} & \pms{0.0085}{0.0010} & \pms{1.207}{0.064} & \pms{\textcolor{ranksecond}{\underline{0.0048}}}{0.0015} \\
\midrule
\sys{} & \pms{\textcolor{rankfirst}{\textbf{0.136}}}{0.006} & \pms{\textcolor{rankfirst}{\textbf{0.950}}}{0.003} & \pms{\textcolor{rankfirst}{\textbf{0.648}}}{0.023} & \pms{\textcolor{rankfirst}{\textbf{0.0039}}}{0.0029} & \pms{\textcolor{rankfirst}{\textbf{1.097}}}{0.019} & \pms{\textcolor{rankfirst}{\textbf{0.0016}}}{0.0007} \\
\bottomrule
\end{tabular}
\caption{
Results on benchmarks that predicts the later behaviors of the same participants.
The best and second-best results are shown in
\textcolor{rankfirst}{\textbf{bold red}} and
\textcolor{ranksecond}{\underline{underlined blue}}, respectively. Subscripted $\pm$ values indicate std over three runs.
}
\label{tab:main-seen}
\end{table*}

\section{Evaluation}
\label{sec:eval}
In this section, we evaluate our method for generating behavioral programs. Here, we use SimProgrammer itself to conduct this evaluation.
\subsection{Settings}

\paragraph{Benchmarks.}
We use seven public benchmarks of human decision-making.
We evaluate how well the generated programs predict the actions of unseen participants on four benchmarks: the prisoner's dilemma \citep{embrey2018cooperation}, the public goods game \citep{herrmann2008antisocial}, Swissmetro \citep{bierlaire2001acceptance}, and Airline \citep{Garrow_2007}.
We also evaluate how well the generated programs predict later actions by the same participants on the remaining three benchmarks: the multi-attribute decision-making (MADM) task \citep{hilbig2014generalized}, the reinforcement learning and working memory (RLWM) task \citep{collins2012how}, and the Two-step task \citep{FeherdaSilva2020}.
See Appendix~\ref{app:data} for details of the datasets and data splits.

\paragraph{Baselines.}
We compare our method with XGBoost \citep{chen2016xgboost}, a multinomial logit model, and LLM agents prompted to choose actions directly. 
We also compare with two LLM-based methods for generating behavioral programs: GeCCo \citep{rmus2025generating} and CogFunSearch \citep{castro2025discovering}.
See Appendix~\ref{app:baselines} for the details of each baseline.

\paragraph{Metrics.}
To assess how well each method predicts individual actions, we report log loss, the negative log likelihood per observed action, for methods that assign action probabilities. 
For Swissmetro, Airline, and MADM, we also report accuracy (Acc.), the fraction of predicted actions that match the observed actions. To assess how well each method reproduces patterns in human behavior, we report squared errors between simulated and observed statistics. These are the cooperation rate by round (Coop.) and in the first round (Round 1) for the prisoner’s dilemma, the mean contribution (Contrib.) for the public goods game, accuracy over repeated presentations (Learning curve) for RLWM, and the probability of repeating the previous trial’s first-stage action (Stay prob.) for Two-step.
See Appendix~\ref{app:metrics} for more details.

\begin{figure*}[t]
\centering
\setlength{\fboxsep}{0pt}
\setlength{\fboxrule}{0.3pt}
\newcommand{\guisnapshot}[1]{%
  \fbox{\includegraphics[width=\dimexpr0.48\textwidth-2\fboxrule\relax]{figures/gui_#1.png}}}
\begin{tabular}{@{}c@{\hspace{0.02\textwidth}}c@{}}
\guisnapshot{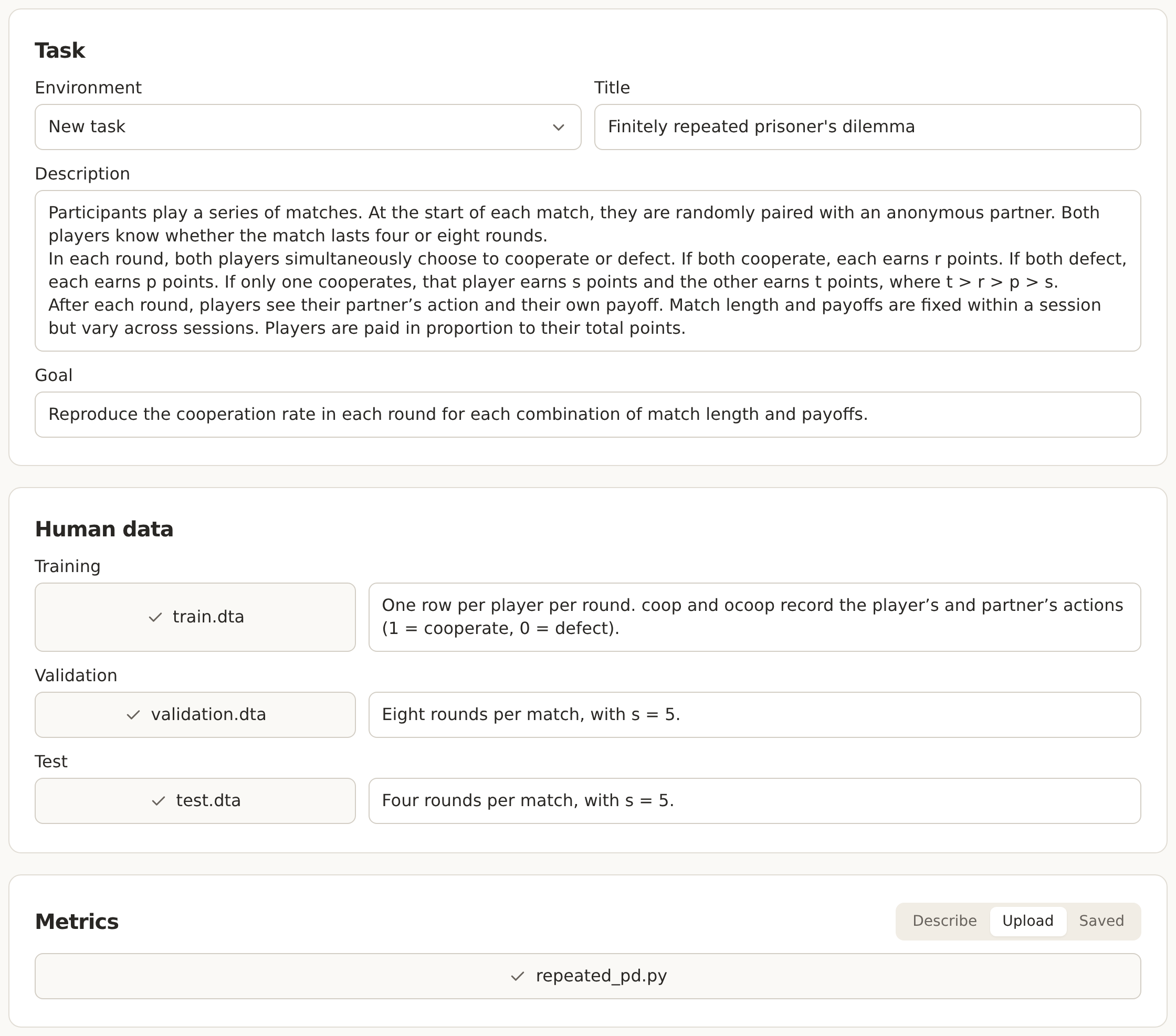} & \guisnapshot{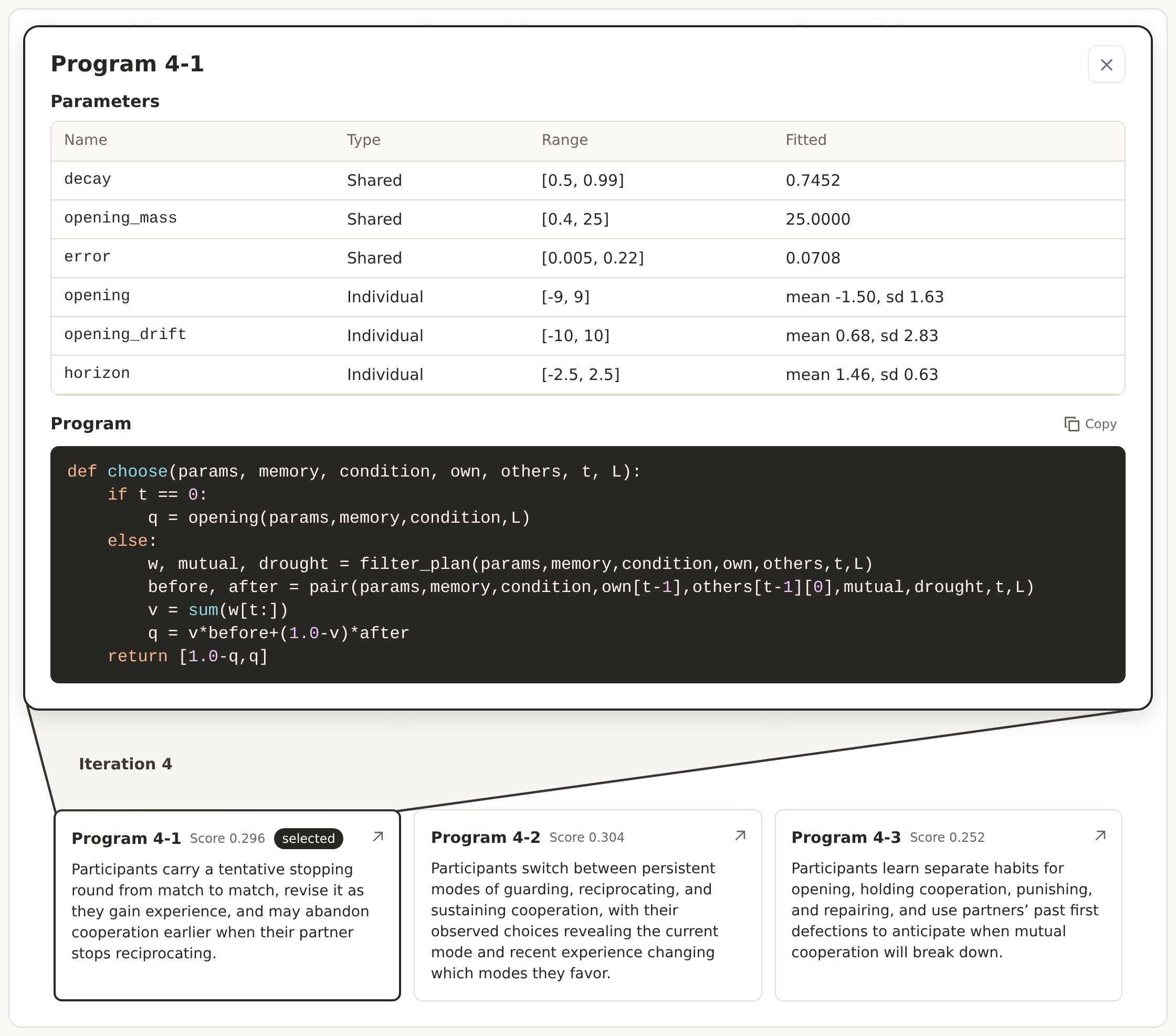} \\
\small (a) Task specification & \small (c) Behavioral program generation \\[0.6em]
\guisnapshot{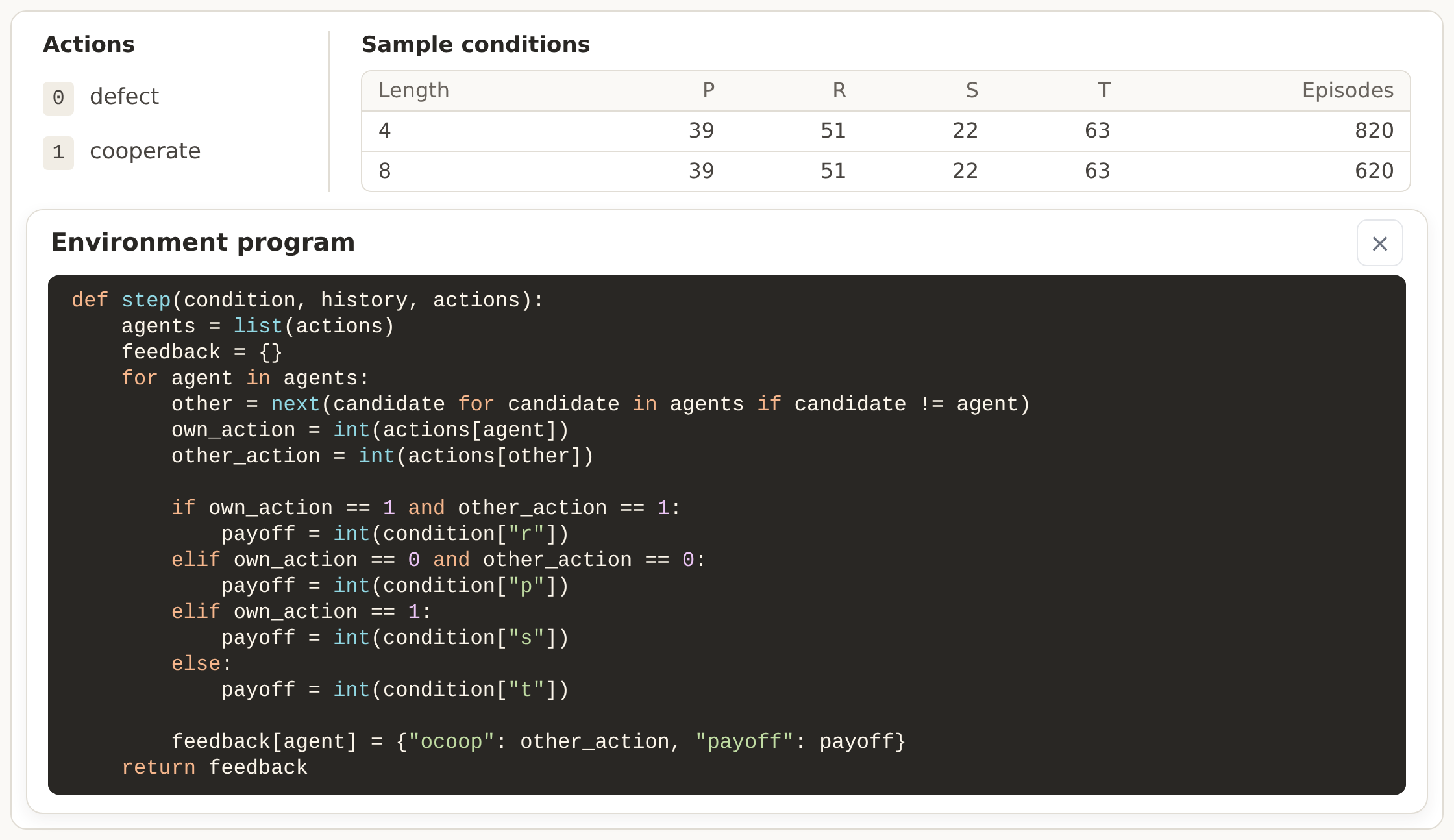} & \guisnapshot{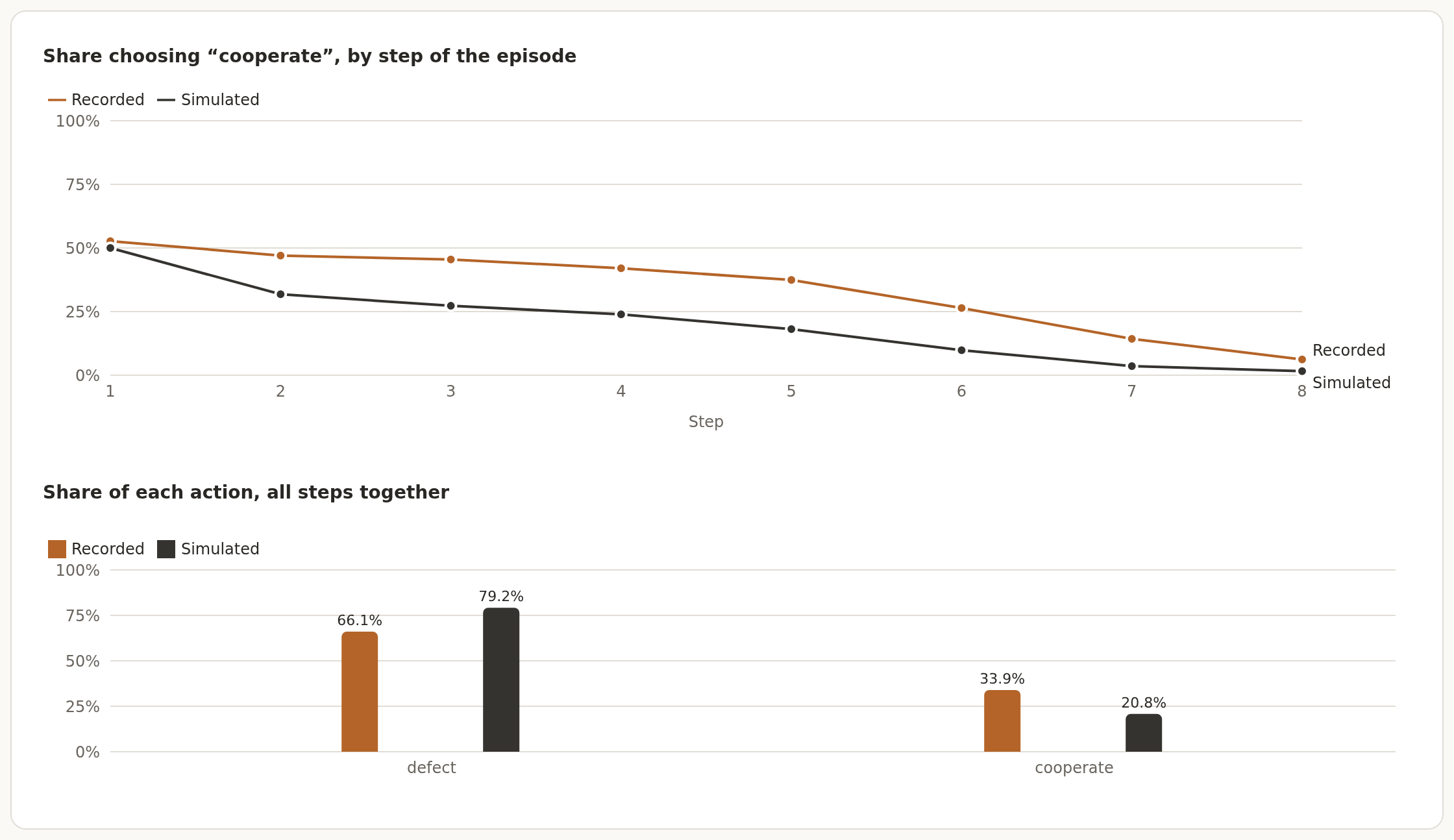} \\
\small (b) Environment construction & \small (d) Recorded and simulated behavior
\end{tabular}
\caption{Screenshots of the SimProgrammer GUI at each phase.}
\label{fig:gui}
\end{figure*}

\paragraph{Other settings.}
We use GPT-6.2 Sol with medium reasoning effort for all LLM-based methods.
They generate 12 canidate programs (ours generates three candidates per iteration over four iterations and uses up to three earlier candidates as feedback).
After program selection, we refit the selected programs on the combined training and validation data before testing.
We compute the metrics for simulated behavior using 100 simulations per method, with a single simulation for the LLM agents.
We report the mean and standard deviation over three runs with different seeds for each stochastic method.

\subsection{Results}
\label{sec:eval-main}
Table~\ref{tab:main-new} shows the results for unseen participants.
SimProgrammer ranks first on both metrics for Airline. In the repeated prisoner’s dilemma, multinomial logit reproduces cooperation rates well, possibly because it models the first round separately and uses both players’ previous actions in later rounds. XGBoost performs well on the public goods game and Swissmetro, where its trees can capture interactions among recent contributions and feedback or between travel attributes and traveler characteristics. However, SimProgrammer ranks in the top two on five of the seven metrics across these three benchmarks and is only 0.0042 behind second place on Coop.

Table~\ref{tab:main-seen} shows the results for the later behavior of the same participants. SimProgrammer outperforms the baselines on all reported metrics. In RLWM, participants learn which key is correct for each image from feedback, with a new set of images in each block. One of our programs keeps the participant’s accuracy from earlier blocks in memory and uses it to adjust how much they learn from feedback in the current block. This may help explain why SimProgrammer reproduces the learning curve more closely than GeCCo and CogFunSearch, whose programs learn from feedback within each block.

Across seven benchmarks, SimProgrammer ranks first on nine of the 15 metrics and second on four. These results demonstrate that SimProgrammer generalizes sufficiently well across tasks to serve as a general-purpose framework.

\section{User Interface}
\label{sec:user_interface}

Figure~\ref{fig:gui} shows the GUI of \sys{} for the repeated prisoner's dilemma.
Users first describe the task and upload human data and an evaluation script (a). They can then inspect the generated environment program to see how each player’s payoff is computed (b). For each candidate behavioral program, users can examine its code and fitted parameters (c). Finally, they can compare the observed and simulated cooperation rates by round (d).
Users can also explore different scenarios by varying the task conditions.
For detailed instructions, see the accompanying demo video.

\section{Conclusion}

In this paper, we proposed SimProgrammer, a general-purpose framework to automate the entire process of human simulation programming. We also introduced a new program optimization method and packaged the framework as an integrated system. SimProgrammer provides high-quality behavioral programs that help practitioners simulate human behavior to inform real-world decisions and give researchers their baselines and references for developing new behavioral models.

\section*{Acknowledgments}

The author implemented code with the assistance of Claude Code and Codex.  However, the system, methodology, and evaluation were designed by the author, who carefully reviewed the implementation. 
The author also used ChatGPT and Claude.ai to refine the phrasing in the manuscript.

\clearpage

\bibliography{refs}

\clearpage
\appendix

\section{License}
Our code is released under NTT’s proprietary license, which permits research use only. As our framework is not intended for commercial use, this restriction does not pose a significant limitation.

\section{Related Work}

\paragraph{Modeling human decision-making.}
A common approach to modeling human decision-making is to manually specify decision rules and estimate their parameters from human data.
For example, researchers have modeled cooperation in the repeated prisoner's dilemma \citep{nay2016predicting}, travel mode choice \citep{bierlaire2023biogeme}, and multi-attribute decision-making \citep{hilbig2014generalized}.

\paragraph{Simulating human decision-making with LLMs.}
Recent studies have used LLMs to simulate human decision-making by prompting them to act as participants \citep{argyle2023out,aher2023using,tang-etal-2025-gensim,horton2023homo,park2024simulations}.
However, several studies have shown that LLMs do not always accurately reproduce human behavior~\citep{toubia2025twin,larooij2025critical,hu2025simbench,cummins2025threat,hullman2026validating}.
Instead of simulating participants directly with an LLM, our framework simulates them through LLM-generated behavioral programs.

\paragraph{Generating behavioral programs with LLMs.}
GeCCo \citep{rmus2025generating} and CogFunSearch \citep{castro2025discovering} use LLMs to generate cognitive models that explain observed human behavior. GeCCo evaluates candidate models based on their goodness of fit and complexity, while CogFunSearch uses cross-validation within each participant’s data.
Our method differs from these approaches in two ways. First, we propose a common template for behavioral programs that separates shared and individual parameters and maintains each participant’s memory across episodes. This allows a single program to capture individual differences and the influence of past experiences on subsequent actions. Second, we propose an iterative optimization method that guides the LLM’s search for programs that generalize to unseen participants or predict later actions by the same participants, whereas existing methods focus on explaining observed behavior.

\paragraph{Automating simulation construction.}
Several studies have proposed frameworks for constructing simulations from natural language descriptions \citep{wang2025yulan,he2026absclaw,chen2026agorasim}.
G-Sim \citep{holt2025gsim} generates simulators to predict the effects of interventions on complex systems, such as supply chains and hospital bed scheduling.
SOCIA-\(\nabla\) \citep{hua2025socia} generates spatially grounded simulators for human mobility and mask adoption.
In contrast, our framework focuses on modeling individual human decision-making across a wide range of tasks using behavioral programs fitted to observed human behavior.

\providecommand{\pms}[2]{#1{\scriptsize$\pm$#2}}
\providecolor{rankfirst}{RGB}{200,30,30}
\begin{table*}[t]
\centering\footnotesize
\setlength{\tabcolsep}{3pt}
\begin{tabular*}{\textwidth}{@{\extracolsep{\fill}}lccccccc@{}}
\toprule
LLM & PD & PGG & Swissmetro & Airline & MADM & RLWM & Two-step \\
\midrule
GPT-6.2 Sol & \pms{\textcolor{rankfirst}{\textbf{0.247}}}{0.003} & \pms{\textcolor{rankfirst}{\textbf{2.097}}}{0.013} & \pms{\textcolor{rankfirst}{\textbf{0.663}}}{0.002} & \pms{\textcolor{rankfirst}{\textbf{0.632}}}{0.007} & \pms{\textcolor{rankfirst}{\textbf{0.136}}}{0.006} & \pms{\textcolor{rankfirst}{\textbf{0.648}}}{0.023} & \pms{\textcolor{rankfirst}{\textbf{1.097}}}{0.019} \\
GPT-6 Luna & \pms{0.272}{0.010} & \pms{2.529}{0.095} & \pms{0.713}{0.044} & \pms{0.657}{0.006} & \pms{0.145}{0.007} & \pms{0.704}{0.041} & \pms{1.173}{0.040} \\
gpt-oss-120b & \pms{0.444}{0.031} & \pms{3.040}{0.254} & \pms{0.818}{0.156} & \pms{0.699}{0.059} & \pms{0.252}{0.086} & \pms{1.143}{0.046} & \pms{1.322}{0.021} \\
Gemma 4 12B & \pms{0.424}{0.075} & \pms{5.839}{0.817} & \pms{0.751}{0.012} & \pms{3.538}{1.891} & \pms{0.193}{0.052} & \pms{1.108}{0.013} & \pms{1.363}{0.096} \\
\bottomrule
\end{tabular*}
\caption{Log loss of \sys{} with different LLMs. Lower is better. PD and PGG denote the prisoner's dilemma and the public goods game, respectively. The lowest values are in \textcolor{rankfirst}{\textbf{bold red}}.}
\label{tab:underlying-llm}
\end{table*}

\section{Details of Experimental Settings}
\subsection{Benchmarks}
\label{app:data}

\paragraph{Prisoner's dilemma.}
Participants are randomly paired at the start of each match \citep{embrey2018cooperation}.
In each round, both participants simultaneously choose whether to cooperate or defect.
Each participant then observes the other participant's action and their own payoff.
The experiment combines two match lengths (four or eight rounds) with two payoff matrices, yielding four conditions.
We use two conditions for training, one for validation, and one for testing.
We report the mean over four splits, with each condition used once for testing.

\paragraph{Public goods game.}
We use data from games without punishment in 16 cities \citep{herrmann2008antisocial}.
The same four participants play together for ten rounds.
In each round, each participant receives 20 tokens and decides how many to contribute to a common project.
Each participant keeps the remaining tokens and receives 40\% of the group's total contribution.
We use eight cities for training, four for validation, and four for testing.
We report the mean over four splits, with each city used once for testing.

\paragraph{Swissmetro.}
We use survey responses for commuting and business trips.
Each respondent makes nine choices among the train, the proposed Swissmetro service, and a car if available.
Travel times and costs vary across the nine choices.
We use 452 respondents for training and 150 each for validation and testing.

\paragraph{Airline.}
Each respondent chooses among a nonstop flight and two one-stop flights, one of which requires a change of airline.
Respondents see the fare, departure and arrival times, travel time, and legroom for each itinerary.
We use the choices of 1{,}895 respondents for training, 632 for validation, and 1{,}082 for testing.

\paragraph{MADM.}
On each trial, participants decide which of two fictitious products is of higher quality based on ratings from four experts.
Each expert gives each product a positive or negative rating.
The ratings are shown in decreasing order of the experts' reliability.
For each of the 79 participants, we use the first 58 trials for training, the next 19 for validation, and the last 19 for testing.

\paragraph{RLWM.}
The GeCCo dataset \citep{rmus2025generating} contains the first nine of the ten blocks in \citet{Rmus_2023}.
In each block, participants learn from feedback which of three keys to press for each of three or six new images.
For each of the 78 participants, we use the first five blocks for training, the next two for validation, and the last two for testing.

\paragraph{Two-step.}
We use the Magic Carpet data from \citet{FeherdaSilva2020}.
For program generation, we use GeCCo's spaceship scenario.
Participants choose between two spaceships.
Each reaches its intended planet with probability 0.7 and the other with probability 0.3.
Participants then choose between two aliens whose reward probabilities change gradually.
We treat both choices as a single action.
For each of the 24 participants, we use the first 60\% of trials for training, the next 20\% for validation, and the last 20\% for testing.
We then exclude trials with missing responses for all methods.

\subsection{Baselines}
\label{app:baselines}
\paragraph{XGBoost and multinomial logit.}
We tune XGBoost following \citet{MLR23} and use the features of \citet{10.1257/mic.20220148} for the prisoner's dilemma.
For multinomial logit, we follow \citet{nay2016predicting} for the prisoner's dilemma, \citet{bierlaire2023biogeme} for Swissmetro, and \href{https://transp-or.epfl.ch/courses/dca2017/labs/lab6/MNL_Airline_Seg_Tests.zip}{EPFL's model with log fares} for Airline.
For MADM, we use the weighted additive model of \citet{hilbig2014generalized}.
Otherwise, we use variables from the current and past three steps.

\paragraph{LLM agents.}
We follow the prompting procedures of \citet{Akata2025} for the prisoner's dilemma and \citet{mei2024turing} for the public goods game.
For Swissmetro and Airline, we include the four most similar examples from the training data in each prompt.
We select among the four retrieval strategies of \citet{xu2026benchmarkingretrievalaugmentedgenerationstrategies} on the validation data.
For MADM and RLWM, we present each participant's trials in the format of Psych-101 \citep{Binz2025}.
For Two-step, we use the CogBench prompt \citep{pmlr-v235-coda-forno24a}.

\paragraph{GeCCo and CogFunSearch.}
We use the authors' implementation of GeCCo and reimplement CogFunSearch based on the original paper.
On the training data, GeCCo minimizes the Bayesian information criterion, while CogFunSearch maximizes mean normalized likelihood using two-fold cross-validation.
After the search, we select the final program for each method on the validation data using Eq.~\ref{eq:select}. We handle unseen participants as in \sys{}.

\subsection{Metrics}
\label{app:metrics}
We use the most probable action or a single LLM response to compute accuracy.
We average squared errors over equally weighted groups.
We compute cooperation rates by round within blocks of five matches and first-round rates by match number.
We group contributions by city and round, learning curves by set size, and stay probabilities by the previous transition and reward \citep{daw2011model}.

\section{Performance Across Different LLMs}
\label{app:underlying-llm}
Table 3 shows that stronger LLMs tend to generate behavioral programs that predict human actions more accurately. The results indicate that Our framework requires a powerful LLM such as GPT-6.2 Sol to generate high-quality programs.
However, even with GPT-6.2 Sol, generating 12 candidates costs only \textasciitilde\$1 and takes \textasciitilde2 hours.

\end{document}